\documentclass[10pt,twocolumn,letterpaper]{article}
\usepackage[textwidth=6.875in,textheight=9.15in,columnsep=0.3125in,centering]{geometry}
\usepackage{times,xspace,graphicx,amsmath,amssymb,booktabs,multirow,xcolor}
\usepackage[numbers,sort&compress]{natbib}
\usepackage[font=small,labelsep=period]{caption}
\usepackage{subcaption}
\usepackage[colorlinks,allcolors=blue!55!black]{hyperref}
\newcommand{\eg}{\textit{e.g.}\xspace}

\title{\bfseries SurgTree: Instrument--Part Trees for Stereo-Temporal Surgical Instrument Segmentation}
\author{Yahui Zhou \quad Xinning Yao \quad Tianhang Liu \quad Yanfei An \quad Jingjing Wang\\[3pt]
Haozhe Cui \quad Fugen Zhou \quad Xiangzhi Bai \quad Bo Liu\\[5pt]
\normalsize Beihang University}
\date{}
\begin{document}
\maketitle
\begin{abstract}
Surgical instruments often differ only in small parts, such as the wrist and clasper, that may be degraded
in the current view yet visible in the other stereo view or an earlier frame.
Exploiting such cues requires knowing which part belongs to which instrument across observations,
which neither single-frame part-aware methods nor instrument-level stereo-temporal methods provide.
We propose SurgTree, a causal stereo framework that represents each instrument as an instrument--part tree,
whose root and parts refine each other, and uses these trees as the unit of evidence across views and time.
The trees of each instrument form an evidence forest, whose part evidence, together with the matched historical roots, 
is read jointly with reliability-weighted attention and routed separately to recognition and localization, while masks are still decoded from current-frame features.
SurgTree achieves the highest ChIoU and mcIoU among the compared methods on EndoVis 2018, EndoVis 2017,
and GraSP, with the largest per-class gains on instruments that prior methods often misrecognize.
\end{abstract}

\begin{figure}[t]
    \centering
    \includegraphics[width=\columnwidth]{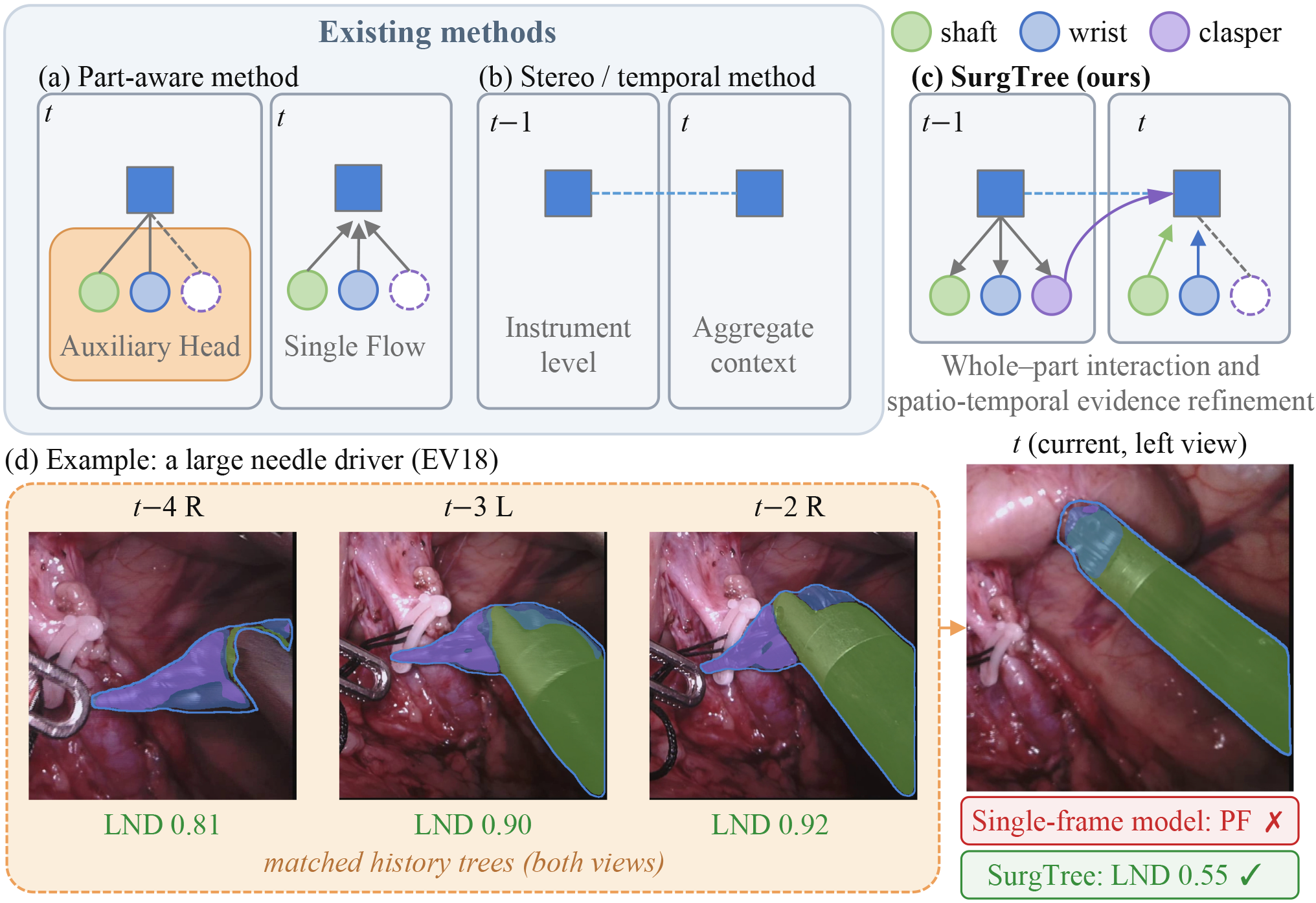}
    \caption{\textbf{Existing designs and SurgTree.}
    (a)~Part-aware methods use parts within a single frame, either as an auxiliary head (\eg~\cite{surgpis}) or in a
    single part-to-whole flow (\eg~\cite{surgicalpartsam}), so a degraded part leaves no evidence.
    (b)~Stereo and temporal methods (\eg~\cite{matis,lacoste,tedi}) aggregate context at the instrument level, without parts.
    (c)~SurgTree couples top-down part decoding with bottom-up part evidence and reads the part evidence of matched
    trees across views and time, while masks are decoded from current-frame features.
  (d)~EV18 example: at $t$ the clasper of a large needle driver is barely visible, and a single-frame model
  predicts PF; its matched historical trees from both views, in which the clasper is clearly visible, predict LND,
  and SurgTree recovers the correct class.
}
    \label{fig:teaser}
\end{figure}

\section{Introduction}
\label{sec:intro}

Surgical instrument semantic segmentation is essential for intraoperative scene understanding, 
supporting instrument-aware navigation and surgical workflow analysis.
However, reliable instrument recognition cannot rely on global appearance alone: 
different instruments often share similar overall shapes and differ primarily in subtle functional parts, 
such as the shaft, wrist, and clasper.
These local structures provide critical discriminative evidence for fine-grained recognition, 
yet their appearance is frequently degraded by partial occlusion, specular reflection, or rapid motion.
Importantly, part cues that are degraded or ambiguous in the current view may be more reliably observed in another stereo view or an earlier frame, 
making complementary observations valuable for accurate instrument recognition.

Exploiting such complementary evidence requires more than detecting parts or associating observations: 
the correspondence between each instrument and its discriminative parts must be preserved across views and time.
Existing part-aware approaches, such as SurgicalPart-SAM~\cite{surgicalpartsam} and SurgPIS~\cite{surgpis}, 
incorporate instrument composition through part-to-whole feature fusion or a top-down part-query branch, respectively.
However, neither couples parent-guided part decoding with instance-level feedback of the observed part evidence,
nor carries this evidence across views and time.
Meanwhile, stereo and video approaches~\cite{matis,lacoste,tedi,bundele2026remedi} associate or aggregate instrument-level queries, 
pixel features, or memory representations across views and time, 
but lack an explicit mechanism to preserve and retrieve internal whole--part relationships.
Consequently, no existing method tracks which part evidence belongs to which instrument across views and time.

To bridge this gap, we propose \textbf{SurgTree}, 
a causal stereo framework that treats each instrument as an interactive whole--part hierarchy and uses this structure to organize evidence across observations.
For each candidate instrument, SurgTree constructs an \emph{Instrument--Part Tree} (IPT), 
in which parent context guides part decoding, 
while the resulting part tokens pooled from image features provide bottom-up evidence to refine the corresponding instrument representation.
We then associate the IPTs of the same physical instrument across stereo views and previous time steps into an \emph{evidence forest}, 
allowing complementary structural cues to contribute to the same instrument hypothesis even when the current observation is degraded or incomplete.
Building on this representation, 
our \emph{Spatio-Temporal Evidence Refinement} (STER) module selectively reads multi-source part evidence according to its reliability, 
complemented by a parallel readout of historical instrument-level context.
The resulting information is routed through separate recognition and localization pathways, 
so that cross-observation evidence improves recognition while masks are decoded from current-frame features.

Our main contributions are summarized as follows:
\begin{itemize}
    \item \textbf{Instrument--Part Trees.}
    A bidirectional whole--part representation in which each part keeps its instance membership and role,
    making part evidence a unit that can be matched and reused across observations (Sec.~\ref{sec:tree}).

    \item \textbf{Spatio-temporal evidence refinement.}
    STER reads each instrument's evidence forest with reliability-weighted attention and routes the result separately
    to recognition and localization, so that other views and frames can correct the class while masks are still decoded
    from current-frame features (Sec.~\ref{sec:routing}).

    \item \textbf{Experimental validation.}
    SurgTree achieves the highest ChIoU and mcIoU among the compared methods on EndoVis 2018, EndoVis 2017, and GraSP,
    with competitive ISI-IoU, and ablations confirm the contributions of both IPT and STER.
\end{itemize}

\section{Related Work}
\label{sec:related}

\subsection{Surgical Instrument Semantic Segmentation}

Early surgical instrument segmentation methods primarily rely on convolutional encoder--decoder architectures for pixel-level prediction, 
such as TernausNet~\cite{iglovikov2018ternausnet,shvets2018automatic} built upon U-Net~\cite{ronneberger2015unet}.
Subsequent works shift toward instance- and query-based modeling: ISINet~\cite{isinet} introduces instance-based prediction with temporal consistency, 
Mask-then-Classify~\cite{kurmann2021mask} decouples mask generation from categorization, 
S3Net~\cite{s3net} improves fine-grained discrimination via multi-scale mask attention, 
and QPD~\cite{qpd2023} enhances query initialization with a learnable proposal decoder, 
paralleling mask-classification paradigms in general segmentation~\cite{cheng2021per,mask2former,maskdino2023}.

More recently, visual foundation and vision--language models have been adapted to surgical scenes.
Extending SAM~\cite{sam} and MedSAM~\cite{ma2024medsam}, 
Surgical-DeSAM~\cite{sheng2024surgicaldesam} automates box prompting via object detection, 
while SurgicalSAM~\cite{surgicalsam} employs class-prototype prompting and contrastive learning to distinguish visually similar instruments.
TP-SIS~\cite{zhou2023text} further integrates pretrained vision--language representations into text-prompted mask decoding.
Despite stronger visual representations, most of these methods operate on single frames and do not maintain structured whole--part evidence across observations.

\subsection{Part-Aware Surgical Instrument Segmentation}

Surgical instruments comprise distinct functional parts whose local appearance provides fine-grained cues for class discrimination.
While general-scene methods explore bottom-up composition and multi-granularity part segmentation~\cite{de2021part,he2023compositor,de2024task,partglee}, 
recent surgical approaches have begun explicitly incorporating part-level information.
SurgicalPart-SAM~\cite{surgicalpartsam} employs collaborative category- and part-level prompting with part-to-whole adaptive fusion for single-frame decoding, 
whereas SurgPIS~\cite{surgpis} attaches a top-down part query branch to instrument queries under mixed-granularity supervision.

Despite these advances, existing approaches do not establish an instance-level bidirectional reasoning process across observations.
SurgicalPart-SAM relies on prompt-conditioned fusion within isolated frames, 
while SurgPIS treats its top-down part branch primarily as auxiliary training supervision 
without feeding part evidence observed in the image back to refine instrument queries at inference.
\subsection{Stereo-Temporal Surgical Instrument Segmentation}

Temporal context and stereo observations provide complementary cues under occlusion, motion, and viewpoint changes.
Early approaches incorporate optical-flow priors into segmentation~\cite{jin2019incorporating,zhao2020learning},
while instance-based methods such as ISINet~\cite{isinet} enforce temporal consistency.
Subsequent Transformer-based methods explore query-level association and aggregation: 
TraSeTR~\cite{trasetr} transfers tracking cues via contrastive query learning, 
MATIS~\cite{matis} employs video-level Transformers for temporal mask classification, 
and TEDi~\cite{tedi} introduces query memory retrieval and temporal-consistency denoising.

Beyond monocular video, 
LACOSTE~\cite{lacoste} jointly exploits stereo and temporal contexts via disparity-guided feature propagation and a stereo-temporal set classifier, 
alongside a location-agnostic classifier to mitigate spatial bias in category prediction.
ReMeDI-SAM3~\cite{bundele2026remedi} extends SAM3 with relevance- and occlusion-aware memories and re-identification to recover instrument identities after prolonged occlusion.

While these methods leverage cross-observation cues through query association, feature propagation, or memory retrieval, 
they operate predominantly on instrument- or pixel-level representations without preserving each instance's internal whole--part structure.
Consequently, they cannot selectively retrieve role-specific part evidence 
from matched observations or route structured cross-observation cues separately to recognition and to localization grounded in the current view.

\section{Method}

\begin{figure}[t]
    \centering
    \includegraphics[width=\columnwidth]{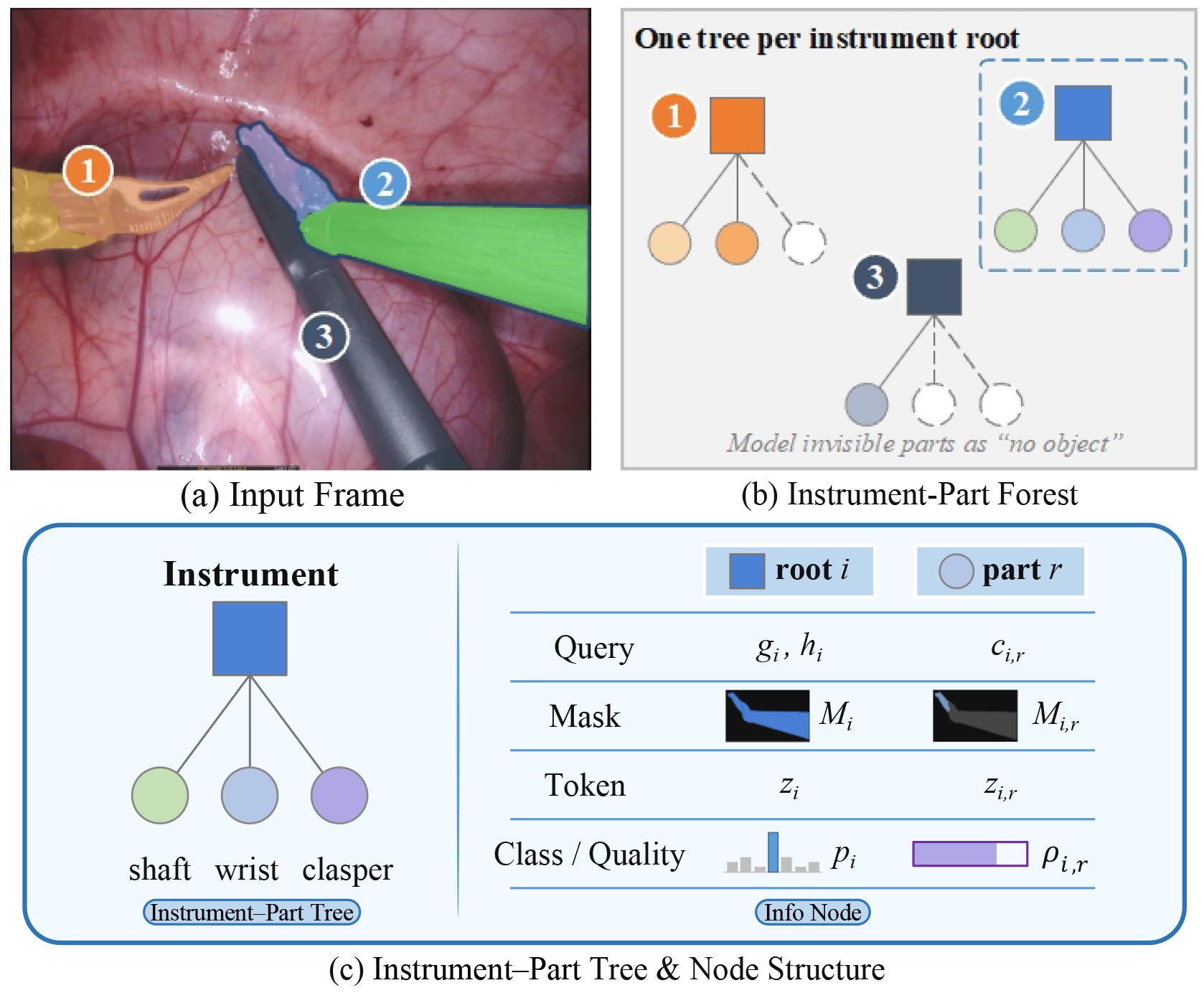}
    \caption{\textbf{Instrument--Part Tree (IPT) structure representation.}
    (a) Input surgical scene with multiple instruments and constituent parts (shaft, wrist, and clasper).
    (b) Each candidate instrument root spawns a structured IPT; invisible or undetected parts are retained as null nodes to preserve structural consistency.
    (c) Each root node $i$ maintains decoupled spatial and class queries ($g_i, h_i$), an instrument mask $M_i$, and a root token $z_i$, while each part node $r$ stores a part query $c_{i,r}$, part mask $M_{i,r}$, part token $z_{i,r}$, and part quality $\rho_{i,r}$ for bidirectional whole--part modeling.}
    \label{fig:TreeStructure}
\end{figure}

\subsection{Instrument--Part Tree Representation}

To jointly model whole-instrument semantics, local structure, and observations across views and time, we introduce the \emph{Instrument--Part Tree} (IPT) representation.

Given an input image, we first obtain instrument-level candidate queries and initial predictions from a Transformer decoder~\cite{detr,mask2former}, which we refer to as the \emph{root decoder}.
For each candidate instrument, we construct an IPT, as illustrated in Fig.~\ref{fig:TreeStructure}(b).
Each IPT consists of a \emph{root node} and three \emph{part nodes} with fixed semantic roles (shaft, wrist, and clasper), 
though the formulation extends directly to any predefined set of part roles.

As shown in Fig.~\ref{fig:TreeStructure}(c), the root node contains a spatial query $g_i$, a class query $h_i$, an instrument mask $M_i$, 
and a root token $z_i$ pooled from the mask features $F_m$ within $M_i$, 
where $F_m$ is the per-pixel embedding produced by the pixel decoder~\cite{mask2former}.
The $r$-th part node contains a part query $c_{i,r}$, a part mask $M_{i,r}$, a part token $z_{i,r}$, and a part quality $\rho_{i,r}$.
An invisible or undetected part is kept as a \emph{null node} that preserves its role position, so that all IPTs share the same organization, and its evidence is suppressed through the part quality.

This structure extends naturally to stereo and temporal observations:
stereo matching and temporal association gather the IPTs of the same physical instrument in both views and at previous time steps into its \emph{evidence forest}.
With a window of eight time steps, an evidence forest contains at most 16 IPTs, two views at each step.

\begin{figure*}[t]
  \centering
  \includegraphics[width=\textwidth]{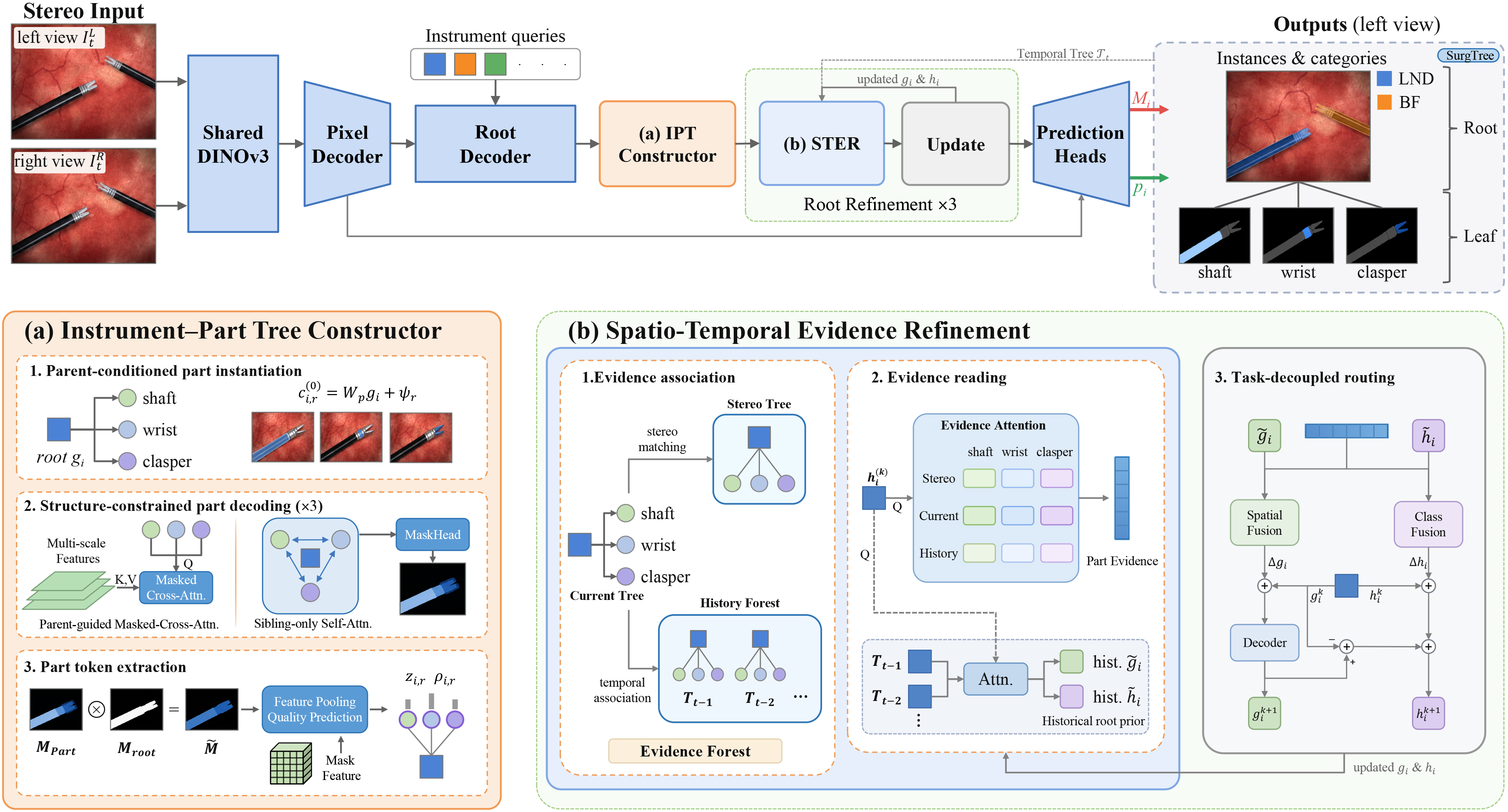}
  \caption{\textbf{Overview of the SurgTree framework.} 
  A shared backbone and a pixel decoder process stereo images $(I^L_t, I^R_t)$. 
  \textbf{(a)}~The IPT Constructor (Sec.~\ref{sec:tree}) instantiates part queries $c_{i,r}$ and extracts tokens $z_{i,r}$ with part qualities $\rho_{i,r}$. 
  \textbf{(b)}~STER (Sec.~\ref{sec:routing}) associates each instrument's IPTs into an evidence forest, reads its part evidence and matched historical roots, and routes class and spatial messages to $h_i$
  and $g_i$, while masks are decoded from current-frame features.}
  \label{fig:architecture}
\end{figure*}

\subsection{Framework Overview}

Based on this structured representation, we build an instrument segmentation framework for stereo surgical video, as shown in Fig.~\ref{fig:architecture}.
Given the left and right images $I_t^L$ and $I_t^R$ at time $t$, a shared backbone and a pixel decoder first extract multi-scale features $F_t$ and mask features $F_m$.
The root decoder then produces a spatial query \(g_i\) for localization and an initial mask \(M_i\); a separate class query \(h_i\), derived from \(g_i\), is used for recognition (Sec.~\ref{sec:routing}).
First, \emph{IPT Constructor} (Sec.~\ref{sec:tree}, Fig.~\ref{fig:architecture}(a)) grows a tree with explicit parent--child relationships from each root query through parent-conditioned part instantiation, structure-constrained part decoding, and part token extraction.
Next, \emph{STER} (Sec.~\ref{sec:routing}, Fig.~\ref{fig:architecture}(b)) reads the evidence forest of each instrument and updates the root through task-decoupled routing.
After three refinement rounds, prediction heads produce instrument classes and segmentation results for the left view.

\subsection{IPT Constructor}
\label{sec:tree}

Surgical instruments have relatively stable part compositions and well-defined hierarchical relationships.
However, different instruments can have highly similar local appearances.
To exploit whole-instrument structural constraints and obtain part representations associated with their parent instances, we design the IPT Constructor.
It consists of three steps.

\paragraph{Parent-conditioned part instantiation.}
Conditioned on $g_i$, we initialize three part queries as
\begin{equation}
    c_{i,r}^{(0)} = W_p g_i + \psi_r,
    \qquad r \in \{1,2,3\}.
    \label{eq:part-query-init}
\end{equation}
Here, $W_p$ is a learnable projection matrix and $\psi_r$ is the embedding of the $r$-th part role.
This parent-conditioned initialization gives each part query both instance information from its parent instrument and a prior for its part role, establishing an explicit link between the root and part nodes.

\paragraph{Structure-constrained part decoding.}
After initialization, the part queries are iteratively updated by a part decoder comprising three Transformer layers.
Each layer contains parent-guided masked cross-attention, sibling-only self-attention, and a feed-forward network.
Building on masked cross-attention~\cite{mask2former}, the cross-attention uses the instrument mask of the root node to constrain where part queries read the multi-scale features $F_t$, encouraging them to focus on their parent instrument.
In subsequent decoder layers, the attention region is further updated using both the previous layer's part prediction and the parent mask.
In the self-attention, the three part queries of each root attend only to one another, modeling structural dependencies among the shaft, wrist, and clasper while keeping part representations of different instruments independent.
A mask head then predicts the part mask $M_{i,r}$ from each decoded part query.

\paragraph{Part token extraction.}
To turn the structured part queries into visual observations usable across views and time, we extract a part token for each part node.
We weight each pixel by the product of the part and parent mask probabilities, keeping only
confident pixels:
\begin{equation}
    \widetilde{M}_{i,r} = \sigma_{0.35}(M_{i,r}) \odot \sigma_{0.5}(M_i),
    \label{eq:part-spatial-weight}
\end{equation}
where $\sigma_{\tau}(x)=\sigma(x)\,\mathbb{I}[\sigma(x)>\tau]$ sets probabilities not exceeding $\tau$ to zero.
The filtered weights are used to pool $F_m$, and a feature projection produces the part token:
\begin{equation}
    z_{i,r}=\operatorname{Proj}
    \left(
    \frac{
        \sum_{x,y}
        \widetilde{M}_{i,r}(x,y) F_m(x,y)
    }{
        \sum_{x,y}\widetilde{M}_{i,r}(x,y)+\epsilon
    }
    \right).
    \label{eq:part-visual-token}
\end{equation}
An independent quality head estimates the part quality $\rho_{i,r}$, which suppresses evidence from missing parts.

Each IPT thus combines instrument-level semantic and spatial information at the root with local visual evidence at the part nodes, each tied to its instance and role.

\subsection{Spatio-Temporal Evidence Refinement}
\label{sec:routing}

The part that distinguishes similar instruments is often barely visible in the current frame,
yet clearly visible in the other view or a recent frame (Fig.~\ref{fig:teaser}(d)).
STER therefore exploits each instrument's evidence forest through three steps: evidence association, evidence reading, and task-decoupled routing.

\paragraph{Evidence association.}
We match each current IPT against the right-view IPTs and the historical IPTs using an affinity that combines
root-token similarity, quality-weighted part-token similarity, and positional proximity.
Only matches that are mutual and unambiguous under a softmax over the candidates and a null option are kept;
they form the IPT's evidence forest.

\paragraph{Evidence reading.}
For instrument root $i$, we collect the part tokens of all IPTs in its evidence forest, from the current IPT, its matched stereo IPT, and its historical IPTs, into a single token set $\mathcal{O}_i$.
Taking the current class query $h_i^{(k)}$ as the query, an evidence attention~\cite{transformer} reads
$\mathcal{O}_i$ and produces the part evidence $e_i^{(k)}$,
so that observations from all views and time steps compete in a single readout.
Following common practice for injecting priors into attention~\cite{mask2former,smca},
we add the logarithm of a reliability prior to the attention logit of each observation,
where the prior combines its part quality, observation age, and stereo matching confidence.
A null slot with a fixed zero logit lets the readout vanish when no observation is reliable.
The keys additionally encode the position, time, view, and part role of each observation, while the values remain the part tokens observed in each image.
In parallel, a historical root attention uses the same query to attend to the matched historical roots
and, with shared attention weights, reads their stored spatial and class queries.
The resulting historical root prior $(\tilde g_i^{(k)}, \tilde h_i^{(k)})$ complements the part evidence
with whole-instrument temporal information.

\paragraph{Task-decoupled routing.}
In object detection, classification and localization are known to benefit from different features~\cite{wu2020rethinking,song2020revisiting,zhang2023decoupled}.
The same holds for cross-observation evidence: it can directly inform the instrument class,
whereas a mask must still follow the instrument's position in the current frame.
We therefore route them separately: a spatial fusion combines $e_i^{(k)}$ with $\tilde g_i^{(k)}$
into a spatial message $\Delta g_i^{(k)}$, and a class fusion combines $e_i^{(k)}$ with $\tilde h_i^{(k)}$
into a class message $\Delta h_i^{(k)}$, each through task-specific gates.
The spatial branch adds $\Delta g_i^{(k)}$ to the spatial query and passes it through the root decoder layer
$\mathcal{D}_k$, which attends to the current frame's multi-scale features $F_t$:
\begin{equation}
    g_i^{(k+1)}=\mathcal{D}_k\left(g_i^{(k)}+\Delta g_i^{(k)}, F_t\right),
    \label{eq:spatial-query-update}
\end{equation}
so that every output mask is decoded from current-frame features.
In parallel, the class query must describe the same instance that $g_i$ localizes,
as in mask-conditioned classification~\cite{kurmann2021mask,mask2former},
while also accumulating class evidence from other views and time steps.
We therefore treat $h_i$ as $g_i$ plus a class-specific residual $h_i - g_i$ and update the two parts separately:
\begin{equation}
    h_i^{(k+1)} = g_i^{(k+1)} + \big(h_i^{(k)} - g_i^{(k)}\big) + \Delta h_i^{(k)},
    \label{eq:semantic-query-update}
\end{equation}
where $h_i^{(0)}$ is the root decoder output $g_i^{(0)}$ plus a projection of the matched historical root's class query, if any.
The shared part follows each spatial update, keeping the class query aligned with the predicted mask,
while the residual accumulates the part and historical evidence;
with $\Delta h_i^{(k)}=0$ and no matched history, $h_i = g_i$, the single shared query of Mask2Former.

\paragraph{Iterative refinement.}
Evidence reading, routing, and the root update are repeated for three rounds.
In each round, the updated class query recomputes the evidence attention over the evidence forest, so that evidence selection sharpens as recognition improves, while the root decoder continues to read current-frame image features.
Finally, the prediction heads map $g_i^{(3)}$ to the instrument mask $M_i$ and $h_i^{(3)}$ to the class
probabilities $p_i$, completing segmentation of the current left view.

\section{Experiments}
\label{sec:experiments}

\begin{table*}[!t]
\centering
\caption{Instrument semantic segmentation results on EndoVis 2018 (\%). Best results are in bold and second-best results are underlined.}
\label{tab:ev18_sota}
\small
\setlength{\tabcolsep}{2pt}
\renewcommand{\arraystretch}{0.95}
\begin{tabular*}{\textwidth}{@{\extracolsep{\fill}}lccccccccccc@{}}
\toprule
\noalign{\vskip -2.5pt}
\multirow{2}{*}{Method} & \multirow{2}{*}{Venue} 
& \multicolumn{3}{c}{Overall Metrics} & \multicolumn{7}{c}{Per-class IoU} \\[-2.5pt]
\cmidrule(lr){3-5}\cmidrule(lr){6-12}
\noalign{\vskip -2.5pt}
 & & ChIoU & ISI-IoU & mcIoU & BF & PF & LND & SI & CA & MCS & UP \\[-2.5pt]
\midrule
Dual-MF~\cite{zhao2020learning,surgicalpartsam} & MICCAI '20 & 70.40 & -- & 35.09 & 74.10 & 6.80 & 46.00 & 30.10 & 7.60 & 80.90 & 0.10 \\
ISINet~\cite{isinet} & MICCAI '20 & 73.03 & 70.97 & 40.21 & 73.83 & 48.61 & 30.98 & 37.68 & 0.00 & 88.16 & 2.16 \\
S3Net~\cite{s3net} & WACV '23 & 75.81 & 74.02 & 42.58 & 77.22 & 50.87 & 19.83 & 50.59 & 0.00 & 92.12 & 7.44 \\
QPD~\cite{qpd2023,lacoste} & MICCAI '23 & 77.77 & 78.43 & 43.90 & 82.80 & 60.94 & 19.96 & 49.70 & 0.00 & 93.93 & 0.00 \\
MATIS (Full)~\cite{matis} & ISBI '23 & 84.26 & 79.12 & 54.04 & 83.52 & 41.90 & 66.18 & 70.57 & 0.00 & 92.96 & 23.13 \\
TP-SIS~\cite{zhou2023text} & NeurIPS '23 & 84.92 & 83.61 & 65.44 & 84.28 & \underline{73.18} & \textbf{78.88} & \textbf{92.20} & 23.73 & 66.67 & 39.12 \\
LACOSTE (Swin-L)~\cite{lacoste} & MedIA '25 & \underline{86.78} & \textbf{85.68} & \underline{66.94} & 85.71 & \textbf{77.68} & 67.97 & 76.39 & 45.29 & 93.27 & 22.27 \\
TEDi~\cite{tedi} & MICCAI '26 & 86.69 & 84.82 & 57.41 & 87.45 & 56.22 & 69.91 & 69.96 & 14.82 & \underline{93.94} & 9.59 \\
\specialrule{\lightrulewidth}{0.5pt}{1.5pt}
PerSAM (Mask)~\cite{persam2024,surgicalsam} & ICLR '24 & 49.21 & 49.21 & 34.55 & 51.26 & 34.40 & 46.75 & 16.45 & 15.07 & 52.28 & 25.62 \\
SurgicalSAM (Class)~\cite{surgicalsam} & AAAI '24 & 80.33 & 80.33 & 58.87 & 83.66 & 65.63 & 58.75 & 54.48 & 39.78 & 88.56 & 21.23 \\
SurgicalPart-SAM (Text)~\cite{surgicalpartsam} & arXiv '24 & 84.24 & 84.24 & 65.71 & \textbf{87.60} & 65.07 & 61.95 & 58.30 & \underline{59.96} & 92.08 & 34.99 \\
MA-SAM2 (Mask)~\cite{masam2_2025} & MICCAI '25 & 64.40 & 64.40 & 56.13 & 56.93 & 44.91 & 66.73 & 36.82 & 37.65 & 75.35 & \underline{74.51} \\
SAM3 (Mask)$^\dagger$~\cite{sam3_2026} & ICLR '26 & 79.37 & 69.76 & 61.55 & 80.42 & 28.33 & \underline{73.51} & 62.61 & 33.89 & 69.92 & \textbf{82.15} \\
\specialrule{\lightrulewidth}{0.5pt}{1.5pt}
\textbf{Ours} & -- & \textbf{88.32} & \underline{85.67} & \textbf{70.42} & \underline{87.56} & 55.85 & 71.25 & \underline{80.32} & \textbf{70.86} & \textbf{94.38} & 32.73 \\
\specialrule{\heavyrulewidth}{0.5pt}{0pt}
\end{tabular*}
\end{table*}

\begin{table*}[!t]
\centering
\caption{Instrument semantic segmentation results on EndoVis 2017 (\%). Best results are in bold and second-best results are underlined.}
\label{tab:ev17_sota}
\small
\setlength{\tabcolsep}{2pt}
\renewcommand{\arraystretch}{0.95}
\begin{tabular*}{\textwidth}{@{\extracolsep{\fill}}lccccccccccc@{}}
\toprule
\noalign{\vskip -2.5pt}
\multirow{2}{*}{Method} & \multirow{2}{*}{Venue} 
& \multicolumn{3}{c}{Overall Metrics} & \multicolumn{7}{c}{Per-class IoU} \\[-2.5pt]
\cmidrule(lr){3-5}\cmidrule(lr){6-12}
\noalign{\vskip -2.5pt}
 & & ChIoU & ISI-IoU & mcIoU & BF & PF & LND & VS & GR & MCS & UP \\[-2.5pt]
\midrule
Dual-MF~\cite{zhao2020learning,matis} & MICCAI '20 & 45.80 & -- & 26.40 & 34.40 & 21.50 & 64.30 & 24.10 & 0.80 & 17.90 & 21.80 \\
ISINet~\cite{isinet} & MICCAI '20 & 55.62 & 52.20 & 28.29 & 38.70 & 38.50 & 50.09 & 27.43 & 2.01 & 28.72 & 12.56 \\
S3Net~\cite{s3net} & WACV '23 & 72.54 & 71.99 & 46.55 & 75.08 & 54.32 & 61.84 & 35.50 & 27.47 & 43.23 & 28.38 \\
QPD~\cite{qpd2023,lacoste} & MICCAI '23 & 77.80 & 79.58 & 56.48 & 70.61 & 45.84 & 80.01 & 63.41 & 33.64 & 66.57 & 35.28 \\
MATIS (Full)~\cite{matis} & ISBI '23 & 71.36 & 66.28 & 40.33 & 68.37 & 53.26 & 53.55 & 31.89 & 27.34 & 21.34 & 26.53 \\
TP-SIS~\cite{zhou2023text,surgicalpartsam} & NeurIPS '23 & 63.37 & 63.37 & 52.74 & 66.42 & 45.46 & 75.20 & 73.44 & 29.95 & 44.02 & 34.67 \\
LACOSTE (Swin-L)~\cite{lacoste} & MedIA '25 & 83.41 & \underline{80.35} & 65.22 & \textbf{80.39} & \textbf{68.93} & 80.84 & 42.26 & 13.16 & \underline{90.02} & 80.96 \\
TEDi~\cite{tedi} & MICCAI '26 & 80.71 & 78.30 & 52.10 & 75.55 & 58.55 & 65.78 & 39.32 & 15.76 & 40.64 & 69.13 \\
\specialrule{\lightrulewidth}{0.5pt}{1.5pt}
PerSAM (Mask)~\cite{persam2024,surgicalsam} & ICLR '24 & 42.47 & 42.47 & 41.81 & 53.99 & 25.89 & 50.17 & 52.87 & 24.24 & 47.33 & 38.16 \\
SurgicalSAM (Class)~\cite{surgicalsam} & AAAI '24 & 69.94 & 69.94 & 67.03 & 68.30 & 51.77 & 75.52 & 68.24 & \underline{57.63} & 86.95 & 60.80 \\
SurgicalPart-SAM (Text)~\cite{surgicalpartsam} & arXiv '24 & 73.94 & 73.94 & 71.06 & 68.89 & 53.16 & \underline{83.80} & 73.20 & \textbf{72.40} & 84.91 & 61.05 \\
MA-SAM2 (Mask)~\cite{masam2_2025} & MICCAI '25 & 62.49 & 62.49 & 59.92 & 54.41 & 50.41 & 64.73 & 73.72 & 32.66 & 72.64 & 70.85 \\
SAM3 (Mask)$^\dagger$~\cite{sam3_2026} & ICLR '26 & \underline{83.73} & 76.04 & \underline{71.42} & 64.03 & 67.86 & \textbf{87.57} & \underline{82.44} & 32.86 & 75.05 & \textbf{90.18} \\
\specialrule{\lightrulewidth}{0.5pt}{1.5pt}
\textbf{Ours} & -- & \textbf{85.41} & \textbf{80.92} & \textbf{74.61} & \underline{76.50} & \underline{68.83} & 79.79 & \textbf{88.12} & 33.13 & \textbf{90.61} & \underline{85.31} \\
\specialrule{\heavyrulewidth}{0.5pt}{0pt}
\end{tabular*}
\end{table*}

\begin{figure*}[!t]
\centering
\includegraphics[width=\textwidth]{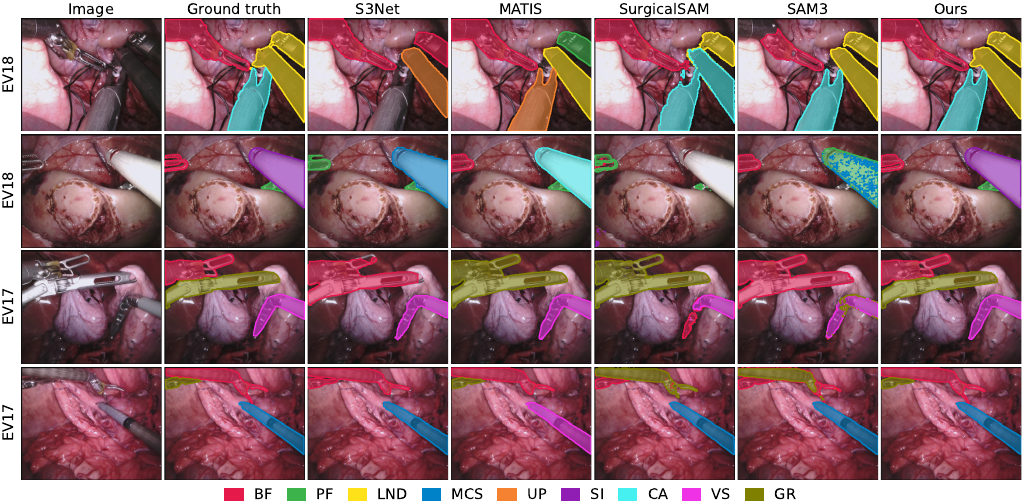}
\caption{\textbf{Qualitative comparison on EndoVis 2018 (top two rows) and EndoVis 2017 (bottom two rows).} 
    We compare SurgTree against representative baselines with publicly reproducible implementations. 
    In these examples, SurgTree correctly classifies visually similar and rare instruments---such as Clip Applier (CA, row 1), Suction Instrument (SI, row 2), 
    and Grasping Retractor (GR, row 3)---while preserving sharp boundaries on fine distal claspers (row 4).}
\label{fig:qualitative_comparison}
\end{figure*}

\subsection{Datasets and Evaluation Metrics}
\label{sec:exp_datasets}
We train and evaluate our method on three public datasets: EndoVis 2018 (EV18), EndoVis 2017 (EV17), and GraSP.

\paragraph{EndoVis 2018 (EV18).}
EV18 originates from the MICCAI 2018 Robotic Scene Segmentation Challenge~\cite{endovis18}.
We follow the predefined ISINet split~\cite{isinet} and evaluate on its 596-frame validation set.
It covers seven instrument classes: Bipolar Forceps (BF), Prograsp Forceps (PF), Large Needle Driver (LND), Suction Instrument (SI), Clip Applier (CA), Monopolar Curved Scissors (MCS), and Ultrasonic Probe (UP).
All samples have left and right views; the model uses stereo observations for prediction and is evaluated on the left view.
We also use the instrument-level instance annotations provided by the official MATIS implementation~\cite{matis}, together with the part annotations of the official EV18 release, used for training videos only.
The part annotations cover three semantic roles: shaft, wrist, and clasper.

\paragraph{EndoVis 2017 (EV17).}
EV17 originates from the MICCAI 2017 Robotic Instrument Segmentation Challenge~\cite{endovis17}.
It covers largely the same instrument classes as EV18, but replaces Suction Instrument and Clip Applier with Vessel Sealer (VS) and Grasping Retractor (GR).
We use paired stereo views as in EV18.
The original challenge also provides part annotations for instruments~\cite{endovis17}, which we use to supervise the part decoder.
We use the four-fold cross-validation protocol provided in prior work~\cite{shvets2018automatic,isinet}.

\paragraph{GraSP.}
GraSP~\cite{ayobi2025tapis} is a multi-granularity surgical scene understanding dataset for robot-assisted radical prostatectomy.
It contains 13 real surgical videos and provides segmentation annotations for seven instrument classes, along with annotations at several other levels.
We use the official dataset split for training and testing.
Because it lacks part-level annotations, we generate pseudo part labels using an EV18-trained part model to supervise the part decoder.

\paragraph{Evaluation metrics.}
For all datasets, the final task is instrument semantic segmentation with seven foreground classes and background.
Following common practice in surgical instrument segmentation, we report Challenge IoU (ChIoU)~\cite{endovis17}, ISI-IoU, and mean class IoU (mcIoU)~\cite{isinet}.
For EV17, we average ChIoU and ISI-IoU across the four folds.
For mcIoU, we first average each class's IoU over the folds where it appears in the ground truth, then average across classes.
For baselines evaluated under different splits in their original papers, 
we report the reproduced results from subsequent benchmarks (indicated by the second citation in each row).
SAM3 results ($^\dagger$) are obtained by running its released model under the Mask protocol described below.

\subsection{Implementation Details}
\label{sec:exp_implementation}

\paragraph{Network architecture.}
We use a pretrained DINOv3-L~\cite{dinov3} backbone followed by a multi-scale adapter, 
a Mask2Former~\cite{mask2former} pixel decoder, and the root decoder, which produces the root queries.
Each root query generates three part queries with explicit part roles.
The evidence forest includes IPTs from up to seven previous time steps.

\paragraph{Training settings.}
We train our models using AdamW~\cite{loshchilov2019decoupled} with a weight decay of 0.05 and a layer-wise learning-rate decay of 0.9 for the backbone.
The effective batch size is 24, and inputs are resized to $640\times800$.
Experiments are conducted on NVIDIA RTX 3090 GPUs.
The training objective combines instrument-level and part-level mask/classification losses.

\subsection{Comparison with Existing Methods}
\label{sec:exp_sota}

\paragraph{EV18 and EV17.}
We compare our method with representative recent surgical instrument segmentation approaches.
According to their main architecture, the baselines are grouped into task-specific and SAM-based methods.
The former include Dual-MF, ISINet, S3Net, QPD, MATIS, TP-SIS, LACOSTE, and TEDi; the latter include PerSAM, SurgicalSAM, SurgicalPart-SAM, MA-SAM2, and SAM3.

Tables~\ref{tab:ev18_sota} and~\ref{tab:ev17_sota} summarize instrument semantic segmentation results on EV18 and EV17, respectively.
For SAM-based methods, we list the prompt types required at inference: 
Mask denotes a ground-truth mask provided for each instrument at its first appearance;
Class denotes a class-specific prototype prompt; and Text denotes a text prompt specifying the instrument class.

On EV18, our method achieves 88.32\% ChIoU and 70.42\% mcIoU, the highest values among the compared methods.
Compared with LACOSTE, ChIoU and mcIoU improve by 1.54 and 3.48 percentage points, respectively.
On EV17, our method achieves 85.41\% ChIoU, 80.92\% ISI-IoU, and 74.61\% mcIoU under four-fold cross-validation, 
outperforming the leading prompt-free baseline LACOSTE by 2.00 and 9.39 percentage points in ChIoU and mcIoU, respectively.
The mcIoU gains concentrate on classes where prior task-specific methods perform poorly,
such as CA on EV18 (70.86\% vs.\ 45.29\% for LACOSTE) and VS on EV17 (88.12\% vs.\ 42.26\%);
PF and UP on EV18 and GR on EV17, which has very few training frames, remain the weakest classes.
Overall, our method achieves the highest ChIoU and mcIoU on both benchmarks alongside competitive ISI-IoU, 
suggesting that routing structured part evidence across stereo-temporal observations helps resolve fine-grained class ambiguity.
Fig.~\ref{fig:qualitative_comparison} shows qualitative comparisons.

\paragraph{GraSP.}
We further evaluate the model on the official GraSP test set to examine the effectiveness of structured part modeling when only monocular observations are available.
Because GraSP lacks stereo pairs and ground-truth part annotations, we train a single-frame IPT variant supervised with pseudo part labels.
As reported in Table~\ref{tab:grasp_sota}, our method achieves 87.78\% ChIoU, 85.37\% ISI-IoU, and 80.57\% mcIoU, outperforming all compared methods across every metric.
The margin is largest in mcIoU (3.03 percentage points over TAPIS-VST, vs.\ 1.17 in ChIoU over TAPIS), consistent with the class-level gains on EV18 and EV17.

\begin{table}[t]
\centering
\caption{
Instrument semantic segmentation results on the official GraSP test set (\%).
Bold and underlining indicate the best and second-best results, respectively.
}
\label{tab:grasp_sota}
\small
\setlength{\tabcolsep}{1.2pt}
\renewcommand{\arraystretch}{0.95}
\begin{tabular*}{\columnwidth}{@{\extracolsep{\fill}}llrrr@{}}
\toprule
Method & Venue & ChIoU & ISI-IoU & mcIoU\\
\midrule
SlowFast~\cite{slowfast2019,ayobi2025tapis} & ICCV '19 & 77.16 & 72.26 & 58.75 \\
TAPIS~\cite{ayobi2025tapis} & MedIA '25 & \underline{86.61} & 83.38 & 77.42 \\
TAPIS-VST~\cite{ayobi2025tapis} & MedIA '25 & 86.36 & \underline{83.51} & \underline{77.54} \\
\specialrule{\lightrulewidth}{0.5pt}{1.5pt}
\textbf{Ours} & -- & \textbf{87.78} & \textbf{85.37} & \textbf{80.57} \\
\specialrule{\heavyrulewidth}{0.5pt}{0pt}
\end{tabular*}
\end{table}

\subsection{Ablation Studies}
\label{sec:exp_ablation}

We conduct controlled ablations using a shared initialization, training schedule, and checkpoint selection rule within each dataset.
First, we evaluate the core architectural components on both EV18 and EV17 (Table~\ref{tab:architecture_ablation}):
(i) w/o IPT replaces the explicit part tree with a single root token processed by the same attention and routing;
(ii) w/o STER replaces task-decoupled STER routing with a single shared root query and unified message path over the same evidence reading; and
(iii) w/o Both combines both removals.
Second, to verify that gains stem from structured tree reasoning rather than extra part-level annotations, we evaluate w/o IPT + Aux. Part on EV18 (Table~\ref{tab:ev18_ablation}, top), 
which attaches an auxiliary part segmentation head to w/o IPT to receive identical part supervision without tree feedback or part routing.
Finally, we isolate observation sources on EV18 (Table~\ref{tab:ev18_ablation}, bottom) by progressively adding stereo and temporal evidence to a current-frame-only variant.
For all variants, Time reports the per-frame inference latency on one RTX 3090 (batch 1), measured on EV18.

\begin{table}[!t]
\centering
\caption{Architecture ablation on EV18 and EV17 (\%). Time in ms.}
\label{tab:architecture_ablation}
\small
\setlength{\tabcolsep}{1.8pt}
\renewcommand{\arraystretch}{0.95}
\begin{tabular}{@{}lccccccc@{}}
\toprule
\noalign{\vskip -2.5pt}
\multirow{2}{*}{Ablation}
& \multicolumn{3}{c}{EV18} & \multicolumn{3}{c}{EV17} & \multirow{2}{*}{Time} \\[-2.5pt]
\cmidrule(lr){2-4}\cmidrule(lr){5-7}
\noalign{\vskip -2.5pt}
 & ChIoU & ISI-IoU & mcIoU & ChIoU & ISI-IoU & mcIoU & \\[-2.5pt]
\midrule
w/o IPT & 86.23 & 82.50 & 57.87 & 84.62 & 79.91 & 72.03 & 274 \\
w/o STER & 85.02 & 81.20 & 54.13 & 84.47 & 79.62 & 72.16 & 277 \\
w/o Both & 85.11 & 80.35 & 52.91 & 84.25 & 79.42 & 72.07 & 269 \\
\specialrule{\lightrulewidth}{0.5pt}{1.5pt}
\textbf{Ours} & \textbf{88.32} & \textbf{85.67} & \textbf{70.42} & \textbf{85.41} & \textbf{80.92} & \textbf{74.61} & 283 \\
\specialrule{\heavyrulewidth}{0.5pt}{0pt}
\end{tabular}
\end{table}

\begin{table}[!t]
\centering
\caption{Part-supervision control and observation-source ablation on EV18 (\%). Time in ms.}
\label{tab:ev18_ablation}
\small
\setlength{\tabcolsep}{3pt}
\renewcommand{\arraystretch}{0.95}
\begin{tabular*}{\columnwidth}{@{\extracolsep{\fill}}lcccc@{}}
\toprule
Variant & ChIoU & ISI-IoU & mcIoU & Time \\
\midrule
w/o IPT + Aux. Part & 86.39 & 82.08 & 59.94 & 274 \\
\specialrule{\lightrulewidth}{0.5pt}{1.5pt}
Current frame only & 86.19 & 82.11 & 58.25 & 178 \\
Current + Stereo view & 86.08 & 82.74 & 61.32 & 261 \\
Current + Temporal history & 87.04 & 84.15 & 63.82 & 192 \\
\textbf{Current + Both (Ours)} & \textbf{88.32} & \textbf{85.67} & \textbf{70.42} & 283 \\
\specialrule{\heavyrulewidth}{0.5pt}{0pt}
\end{tabular*}
\end{table}

As shown in Table~\ref{tab:architecture_ablation}, 
removing either IPT or task-decoupled STER consistently degrades all metrics on both datasets.
Notably, the larger mcIoU gains on EV18 compared with EV17 can be largely attributed to dataset composition:
EV18 validation sequences (particularly sequence 2) exhibit prolonged co-occurrence of visually similar graspers and needle drivers alongside rare classes (CA and UP).
In contrast, each EV17 video contains only one to three visually distinct instrument classes, on which ablated variants already reach 80--90\% IoU,
and its only rare confusable class (GR) has very few training frames.
In Table~\ref{tab:ev18_ablation}, adding auxiliary part supervision without the tree structure (w/o IPT + Aux. Part) yields noticeably lower accuracy than Ours, 
indicating that bidirectional whole--part interaction and structured part routing---rather than extra part labels alone---drive the improvement.
Furthermore, while our current-frame-only variant already achieves 86.19\% ChIoU, adding stereo
and temporal observations individually improves ISI-IoU and mcIoU.
Combining both produces a synergistic 12.17-point mcIoU gain over the current-frame-only variant.
These gains come at a modest cost: IPT and task-decoupled routing add only 9 and 6\,ms per frame,
and the causal history adds 14\,ms to the current-frame-only variant, whereas the second stereo view accounts for most of the latency (83\,ms).
Under the same protocol, SurgicalSAM and SAM3 require 556 and 563\,ms per frame even with ground-truth prompts,
and MATIS requires 114\,ms but relies on future frames.

\section{Conclusion}
\label{sec:conclusion}

We presented SurgTree, a causal stereo framework that organizes evidence across views and time through instrument--part trees,
combining bidirectional whole--part interaction with task-decoupled evidence routing.
It achieves the highest ChIoU and mcIoU among the compared methods on three benchmarks, with its largest per-class gains on instruments that prior methods often misrecognize.
The tree structure also transfers to single-frame monocular input: on GraSP, which lacks stereo pairs and part annotations, a variant trained with pseudo part labels still achieves the best mcIoU.
Future work includes reducing the dependence on part annotations and making association robust to abrupt camera motion.

\section*{LLM Usage Statement}

DeepSeek and GLM were used for translation and language editing across much of the manuscript.
They were also used to critique research ideas proposed by the authors, search for related literature, provide code-related assistance, and generate or modify a small amount of code.
The authors reviewed the AI-assisted material and take responsibility for the content of this work.

{\small
\setlength{\bibsep}{2pt}
}

\begin{thebibliography}{43}
\providecommand{\natexlab}[1]{#1}
\providecommand{\url}[1]{\texttt{#1}}
\expandafter\ifx\csname urlstyle\endcsname\relax
  \providecommand{\doi}[1]{doi: #1}\else
  \providecommand{\doi}{doi: \begingroup \urlstyle{rm}\Url}\fi

\bibitem[Allan et~al.(2019)Allan, Shvets, Kurmann, Zhang, Duggal, Su, Rieke, Laina, Kalavakonda, Bodenstedt, Herrera, Li, Iglovikov, Luo, Yang, Stoyanov, Maier-Hein, Speidel, and Azizian]{endovis17}
Max Allan, Alex Shvets, Thomas Kurmann, Zichen Zhang, Rahul Duggal, Yun-Hsuan Su, Nicola Rieke, Iro Laina, Niveditha Kalavakonda, Sebastian Bodenstedt, Luis Herrera, Wenqi Li, Vladimir Iglovikov, Huoling Luo, Jian Yang, Danail Stoyanov, Lena Maier-Hein, Stefanie Speidel, and Mahdi Azizian.
\newblock {2017 Robotic Instrument Segmentation Challenge}.
\newblock \emph{arXiv preprint arXiv:1902.06426}, 2019.

\bibitem[Allan et~al.(2020)Allan, Kondo, Bodenstedt, Leger, Kadkhodamohammadi, Luengo, Fuentes, Flouty, Mohammed, Pedersen, Kori, Alex, Krishnamurthi, Rauber, Mendel, Palm, Bano, Saibro, Shih, Chiang, Zhuang, Yang, Iglovikov, Dobrenkii, Reddiboina, Reddy, Liu, Gao, Unberath, Kim, Kim, Kim, Kim, Lee, Ullah, Luna, Park, Azizian, Stoyanov, Maier-Hein, and Speidel]{endovis18}
Max Allan, Satoshi Kondo, Sebastian Bodenstedt, Stefan Leger, Rahim Kadkhodamohammadi, Imanol Luengo, Felix Fuentes, Evangello Flouty, Ahmed Mohammed, Marius Pedersen, Avinash Kori, Varghese Alex, Ganapathy Krishnamurthi, David Rauber, Robert Mendel, Christoph Palm, Sophia Bano, Guinther Saibro, Chi-Sheng Shih, Hsun-An Chiang, Juntang Zhuang, Junlin Yang, Vladimir Iglovikov, Anton Dobrenkii, Madhu Reddiboina, Anubhav Reddy, Xingtong Liu, Cong Gao, Mathias Unberath, Myeonghyeon Kim, Chanho Kim, Chaewon Kim, Hyejin Kim, Gyeongmin Lee, Ihsan Ullah, Miguel Luna, Sang~Hyun Park, Mahdi Azizian, Danail Stoyanov, Lena Maier-Hein, and Stefanie Speidel.
\newblock {2018 Robotic Scene Segmentation Challenge}.
\newblock \emph{arXiv preprint arXiv:2001.11190}, 2020.

\bibitem[Ayobi et~al.(2023)Ayobi, P\'{e}rez-Rond\'{o}n, Rodr\'{i}guez, and Arbel\'{a}ez]{matis}
Nicol\'{a}s Ayobi, Alejandra P\'{e}rez-Rond\'{o}n, Santiago Rodr\'{i}guez, and Pablo Arbel\'{a}ez.
\newblock {MATIS: Masked-Attention Transformers for Surgical Instrument Segmentation}.
\newblock In \emph{IEEE International Symposium on Biomedical Imaging (ISBI)}, 2023.

\bibitem[Ayobi et~al.(2025)Ayobi, Rodr\'{i}guez, P\'{e}rez, Hern\'{a}ndez, Aparicio, Dessevres, Pe\~{n}a, Santander, Caicedo, Fern\'{a}ndez, and Arbel\'{a}ez]{ayobi2025tapis}
Nicol\'{a}s Ayobi, Santiago Rodr\'{i}guez, Alejandra P\'{e}rez, Isabela Hern\'{a}ndez, Nicol\'{a}s Aparicio, Eug\'{e}nie Dessevres, Sebasti\'{a}n Pe\~{n}a, Jessica Santander, Juan~Ignacio Caicedo, Nicol\'{a}s Fern\'{a}ndez, and Pablo Arbel\'{a}ez.
\newblock Pixel-wise recognition for holistic surgical scene understanding.
\newblock \emph{Medical Image Analysis}, 106:\penalty0 103726, 2025.

\bibitem[Baby et~al.(2023)Baby, Thapar, Chasmai, Banerjee, Dargan, Suri, Banerjee, and Arora]{s3net}
Britty Baby, Daksh Thapar, Mustafa Chasmai, Tamajit Banerjee, Kunal Dargan, Ashish Suri, Subhashis Banerjee, and Chetan Arora.
\newblock {From Forks to Forceps: A New Framework for Instance Segmentation of Surgical Instruments}.
\newblock In \emph{IEEE/CVF Winter Conference on Applications of Computer Vision (WACV)}, pages 6191--6201, 2023.

\bibitem[Bundele et~al.(2026)Bundele, Hosseinzadeh, and Lensch]{bundele2026remedi}
Valay Bundele, Mehran Hosseinzadeh, and Hendrik P.~A. Lensch.
\newblock {ReMeDI}: Refined memory for disambiguation of identities with {SAM3} in surgical segmentation.
\newblock In \emph{Medical Image Computing and Computer Assisted Intervention (MICCAI)}, 2026.

\bibitem[Carion et~al.(2020)Carion, Massa, Synnaeve, Usunier, Kirillov, and Zagoruyko]{detr}
Nicolas Carion, Francisco Massa, Gabriel Synnaeve, Nicolas Usunier, Alexander Kirillov, and Sergey Zagoruyko.
\newblock {End-to-End Object Detection with Transformers}.
\newblock In \emph{European Conference on Computer Vision (ECCV)}, pages 213--229, 2020.

\bibitem[Carion et~al.(2026)Carion, Gustafson, Hu, Debnath, Hu, Suris, Ryali, Alwala, Khedr, Huang, Lei, Ma, Guo, Kalla, Marks, Greer, Wang, Sun, R{\"a}dle, Afouras, Mavroudi, Xu, Wu, Zhou, Momeni, Hazra, Ding, Vaze, Porcher, Li, Li, Kamath, Cheng, Doll{\'a}r, Ravi, Saenko, Zhang, and Feichtenhofer]{sam3_2026}
Nicolas Carion, Laura Gustafson, Yuan-Ting Hu, Shoubhik Debnath, Ronghang Hu, Didac Suris, Chaitanya Ryali, Kalyan~Vasudev Alwala, Haitham Khedr, Andrew Huang, Jie Lei, Tengyu Ma, Baishan Guo, Arpit Kalla, Markus Marks, Joseph Greer, Meng Wang, Peize Sun, Roman R{\"a}dle, Triantafyllos Afouras, Effrosyni Mavroudi, Katherine Xu, Tsung-Han Wu, Yu Zhou, Liliane Momeni, Rishi Hazra, Shuangrui Ding, Sagar Vaze, Francois Porcher, Feng Li, Siyuan Li, Aishwarya Kamath, Ho~Kei Cheng, Piotr Doll{\'a}r, Nikhila Ravi, Kate Saenko, Pengchuan Zhang, and Christoph Feichtenhofer.
\newblock {SAM 3}: Segment anything with concepts.
\newblock In \emph{International Conference on Learning Representations (ICLR)}, 2026.

\bibitem[Cheng et~al.(2021)Cheng, Schwing, and Kirillov]{cheng2021per}
Bowen Cheng, Alex Schwing, and Alexander Kirillov.
\newblock Per-pixel classification is not all you need for semantic segmentation.
\newblock In \emph{Advances in Neural Information Processing Systems (NeurIPS)}, 2021.

\bibitem[Cheng et~al.(2022)Cheng, Misra, Schwing, Kirillov, and Girdhar]{mask2former}
Bowen Cheng, Ishan Misra, Alexander~G. Schwing, Alexander Kirillov, and Rohit Girdhar.
\newblock {Masked-attention Mask Transformer for Universal Image Segmentation}.
\newblock In \emph{IEEE/CVF Conference on Computer Vision and Pattern Recognition (CVPR)}, pages 1290--1299, 2022.

\bibitem[de~Geus and Dubbelman(2024)]{de2024task}
Daan de Geus and Gijs Dubbelman.
\newblock Task-aligned part-aware panoptic segmentation through joint object-part representations.
\newblock In \emph{IEEE/CVF Conference on Computer Vision and Pattern Recognition (CVPR)}, pages 3174--3183, 2024.

\bibitem[de~Geus et~al.(2021)de~Geus, Meletis, Lu, Wen, and Dubbelman]{de2021part}
Daan de Geus, Panagiotis Meletis, Chenyang Lu, Xiaoxiao Wen, and Gijs Dubbelman.
\newblock Part-aware panoptic segmentation.
\newblock In \emph{IEEE/CVF Conference on Computer Vision and Pattern Recognition (CVPR)}, pages 5485--5494, 2021.

\bibitem[Dhanakshirur et~al.(2023)Dhanakshirur, Shastry, Borgavi, Suri, Kalra, and Arora]{qpd2023}
Rohan~Raju Dhanakshirur, K.~N.~Ajay Shastry, Kaustubh Borgavi, Ashish Suri, Prem~Kumar Kalra, and Chetan Arora.
\newblock Learnable query initialization for surgical instrument instance segmentation.
\newblock In \emph{Medical Image Computing and Computer Assisted Intervention (MICCAI)}, pages 728--738, 2023.

\bibitem[Feichtenhofer et~al.(2019)Feichtenhofer, Fan, Malik, and He]{slowfast2019}
Christoph Feichtenhofer, Haoqi Fan, Jitendra Malik, and Kaiming He.
\newblock {SlowFast} networks for video recognition.
\newblock In \emph{IEEE/CVF International Conference on Computer Vision (ICCV)}, pages 6202--6211, 2019.

\bibitem[Gao et~al.(2021)Gao, Zheng, Wang, Dai, and Li]{smca}
Peng Gao, Minghang Zheng, Xiaogang Wang, Jifeng Dai, and Hongsheng Li.
\newblock {Fast Convergence of DETR with Spatially Modulated Co-Attention}.
\newblock In \emph{IEEE/CVF International Conference on Computer Vision (ICCV)}, pages 3621--3630, 2021.

\bibitem[Gonz\'{a}lez et~al.(2020)Gonz\'{a}lez, Bravo-S\'{a}nchez, and Arbel\'{a}ez]{isinet}
Cristina Gonz\'{a}lez, Laura Bravo-S\'{a}nchez, and Pablo Arbel\'{a}ez.
\newblock {ISINet: An Instance-Based Approach for Surgical Instrument Segmentation}.
\newblock In \emph{Medical Image Computing and Computer Assisted Intervention (MICCAI)}, 2020.

\bibitem[He et~al.(2023)He, Chen, Lin, Yu, and Yuille]{he2023compositor}
Ju He, Jieneng Chen, Ming-Xian Lin, Qihang Yu, and Alan~L Yuille.
\newblock Compositor: Bottom-up clustering and compositing for robust part and object segmentation.
\newblock In \emph{IEEE/CVF Conference on Computer Vision and Pattern Recognition (CVPR)}, pages 11259--11268, 2023.

\bibitem[Iglovikov and Shvets(2018)]{iglovikov2018ternausnet}
Vladimir Iglovikov and Alexey Shvets.
\newblock {TernausNet: U-Net with VGG11 Encoder Pre-Trained on ImageNet for Image Segmentation}.
\newblock \emph{arXiv preprint arXiv:1801.05746}, 2018.

\bibitem[Jin et~al.(2019)Jin, Cheng, Dou, and Heng]{jin2019incorporating}
Yueming Jin, Keyun Cheng, Qi Dou, and Pheng-Ann Heng.
\newblock Incorporating temporal prior from motion flow for instrument segmentation in minimally invasive surgery video.
\newblock In \emph{Medical Image Computing and Computer Assisted Intervention (MICCAI)}, pages 440--448, 2019.

\bibitem[Kirillov et~al.(2023)Kirillov, Mintun, Ravi, Mao, Rolland, Gustafson, Xiao, Whitehead, Berg, Lo, Doll\'{a}r, and Girshick]{sam}
Alexander Kirillov, Eric Mintun, Nikhila Ravi, Hanzi Mao, Chloe Rolland, Laura Gustafson, Tete Xiao, Spencer Whitehead, Alexander~C. Berg, Wan-Yen Lo, Piotr Doll\'{a}r, and Ross Girshick.
\newblock {Segment Anything}.
\newblock In \emph{IEEE/CVF International Conference on Computer Vision (ICCV)}, pages 4015--4026, 2023.

\bibitem[Kurmann et~al.(2021)Kurmann, Marquez-Neila, Allan, Wolf, and Sznitman]{kurmann2021mask}
Thomas Kurmann, Pablo Marquez-Neila, Max Allan, Sebastian Wolf, and Raphael Sznitman.
\newblock Mask then classify: multi-instance segmentation for surgical instruments.
\newblock \emph{International Journal of Computer Assisted Radiology and Surgery}, 16\penalty0 (7):\penalty0 1227--1236, 2021.

\bibitem[Li et~al.(2023)Li, Zhang, Xu, Liu, Zhang, Ni, and Shum]{maskdino2023}
Feng Li, Hao Zhang, Huaizhe Xu, Shilong Liu, Lei Zhang, Lionel~M. Ni, and Heung-Yeung Shum.
\newblock {Mask DINO: Towards a Unified Transformer-Based Framework for Object Detection and Segmentation}.
\newblock In \emph{IEEE/CVF Conference on Computer Vision and Pattern Recognition (CVPR)}, pages 3041--3050, 2023.

\bibitem[Li et~al.(2024)Li, Wu, Zhao, Bai, and Bai]{partglee}
Junyi Li, Junfeng Wu, Weizhi Zhao, Song Bai, and Xiang Bai.
\newblock {PartGLEE: A Foundation Model for Recognizing and Parsing Any Objects}.
\newblock In \emph{European Conference on Computer Vision (ECCV)}, pages 475--494, 2024.

\bibitem[Loshchilov and Hutter(2019)]{loshchilov2019decoupled}
Ilya Loshchilov and Frank Hutter.
\newblock Decoupled weight decay regularization.
\newblock In \emph{International Conference on Learning Representations (ICLR)}, 2019.

\bibitem[Ma et~al.(2024)Ma, He, Li, Han, You, and Wang]{ma2024medsam}
Jun Ma, Yuting He, Feifei Li, Lin Han, Chenyu You, and Bo Wang.
\newblock {Segment Anything in Medical Images}.
\newblock \emph{Nature Communications}, 15:\penalty0 654, 2024.

\bibitem[Ronneberger et~al.(2015)Ronneberger, Fischer, and Brox]{ronneberger2015unet}
Olaf Ronneberger, Philipp Fischer, and Thomas Brox.
\newblock {U-Net: Convolutional Networks for Biomedical Image Segmentation}.
\newblock In \emph{Medical Image Computing and Computer Assisted Intervention (MICCAI)}, pages 234--241, 2015.

\bibitem[Sheng et~al.(2024)Sheng, Bano, Clarkson, and Islam]{sheng2024surgicaldesam}
Yuyang Sheng, Sophia Bano, Matthew~J. Clarkson, and Mobarakol Islam.
\newblock {Surgical-DeSAM: Decoupling SAM for Instrument Segmentation in Robotic Surgery}.
\newblock \emph{International Journal of Computer Assisted Radiology and Surgery}, 19:\penalty0 1267--1271, 2024.

\bibitem[Shvets et~al.(2018)Shvets, Rakhlin, Kalinin, and Iglovikov]{shvets2018automatic}
Alexey~A Shvets, Alexander Rakhlin, Alexandr~A Kalinin, and Vladimir~I Iglovikov.
\newblock Automatic instrument segmentation in robot-assisted surgery using deep learning.
\newblock In \emph{IEEE International Conference on Machine Learning and Applications (ICMLA)}, pages 624--628, 2018.

\bibitem[Sim\'{e}oni et~al.(2025)Sim\'{e}oni, Vo, Seitzer, Baldassarre, Oquab, Jose, Khalidov, Szafraniec, Yi, Ramamonjisoa, Massa, Haziza, Wehrstedt, Wang, Darcet, Moutakanni, Sentana, Roberts, Vedaldi, Tolan, Brandt, Couprie, Mairal, J\'{e}gou, Labatut, and Bojanowski]{dinov3}
Oriane Sim\'{e}oni, Huy~V. Vo, Maximilian Seitzer, Federico Baldassarre, Maxime Oquab, Cijo Jose, Vasil Khalidov, Marc Szafraniec, Seungeun Yi, Micha\"{e}l Ramamonjisoa, Francisco Massa, Daniel Haziza, Luca Wehrstedt, Jianyuan Wang, Timoth\'{e}e Darcet, Th\'{e}o Moutakanni, Leonel Sentana, Claire Roberts, Andrea Vedaldi, Jamie Tolan, John Brandt, Camille Couprie, Julien Mairal, Herv\'{e} J\'{e}gou, Patrick Labatut, and Piotr Bojanowski.
\newblock {DINOv3}.
\newblock \emph{arXiv preprint arXiv:2508.10104}, 2025.

\bibitem[Song et~al.(2020)Song, Liu, and Wang]{song2020revisiting}
Guanglu Song, Yu Liu, and Xiaogang Wang.
\newblock Revisiting the sibling head in object detector.
\newblock In \emph{IEEE/CVF Conference on Computer Vision and Pattern Recognition (CVPR)}, pages 11563--11572, 2020.

\bibitem[Vaswani et~al.(2017)Vaswani, Shazeer, Parmar, Uszkoreit, Jones, Gomez, Kaiser, and Polosukhin]{transformer}
Ashish Vaswani, Noam Shazeer, Niki Parmar, Jakob Uszkoreit, Llion Jones, Aidan~N. Gomez, {\L}ukasz Kaiser, and Illia Polosukhin.
\newblock {Attention Is All You Need}.
\newblock In \emph{Advances in Neural Information Processing Systems (NeurIPS)}, pages 5998--6008, 2017.

\bibitem[Wang et~al.(2025)Wang, Zhao, Xu, and Zhou]{lacoste}
Qiyuan Wang, Shang Zhao, Zikang Xu, and S~Kevin Zhou.
\newblock {LACOSTE: Exploiting stereo and temporal contexts for surgical instrument segmentation}.
\newblock \emph{Medical Image Analysis}, 99:\penalty0 103387, 2025.

\bibitem[Wei et~al.(2026)Wei, Budd, Alabi, Shi, and Vercauteren]{surgpis}
Meng Wei, Charlie Budd, Oluwatosin Alabi, Miaojing Shi, and Tom Vercauteren.
\newblock {SurgPIS: Surgical-instrument-level Instances and Part-level Semantics for Weakly-supervised Part-aware Instance Segmentation}.
\newblock \emph{IEEE Transactions on Medical Imaging}, 2026.

\bibitem[Wu et~al.(2020)Wu, Chen, Yuan, Liu, Wang, Li, and Fu]{wu2020rethinking}
Yue Wu, Yinpeng Chen, Lu Yuan, Zicheng Liu, Lijuan Wang, Hongzhi Li, and Yun Fu.
\newblock Rethinking classification and localization for object detection.
\newblock In \emph{IEEE/CVF Conference on Computer Vision and Pattern Recognition (CVPR)}, pages 10186--10195, 2020.

\bibitem[Yin et~al.(2025)Yin, Wang, Ye, Meng, and Fu]{masam2_2025}
Ming Yin, Fu Wang, Xujiong Ye, Yanda Meng, and Zeyu Fu.
\newblock Memory-augmented {SAM2} for training-free surgical video segmentation.
\newblock In \emph{Medical Image Computing and Computer Assisted Intervention (MICCAI)}, pages 328--337, 2025.

\bibitem[Yuan et~al.(2026)Yuan, Mi, Zhang, and Zhou]{tedi}
Jiahong Yuan, Weiming Mi, Tao Zhang, and Haoyin Zhou.
\newblock {TEDi: Temporal Memory-Enhanced and Denoising Transformer for Surgical Instrument Segmentation}.
\newblock In \emph{Medical Image Computing and Computer Assisted Intervention (MICCAI)}, 2026.

\bibitem[Yue et~al.(2024{\natexlab{a}})Yue, Zhang, Hu, Wu, Ge, Xia, Luo, and Wang]{surgicalpartsam}
Wenxi Yue, Jing Zhang, Kun Hu, Qiuxia Wu, Zongyuan Ge, Yong Xia, Jiebo Luo, and Zhiyong Wang.
\newblock {SurgicalPart-SAM: Part-to-Whole Collaborative Prompting for Surgical Instrument Segmentation}.
\newblock \emph{arXiv preprint arXiv:2312.14481v2}, 2024{\natexlab{a}}.

\bibitem[Yue et~al.(2024{\natexlab{b}})Yue, Zhang, Hu, Xia, Luo, and Wang]{surgicalsam}
Wenxi Yue, Jing Zhang, Kun Hu, Yong Xia, Jiebo Luo, and Zhiyong Wang.
\newblock {SurgicalSAM: Efficient Class Promptable Surgical Instrument Segmentation}.
\newblock In \emph{AAAI Conference on Artificial Intelligence}, 2024{\natexlab{b}}.

\bibitem[Zhang et~al.(2023)Zhang, Song, Liu, and Li]{zhang2023decoupled}
Manyuan Zhang, Guanglu Song, Yu Liu, and Hongsheng Li.
\newblock Decoupled {DETR}: Spatially disentangling localization and classification for improved end-to-end object detection.
\newblock In \emph{IEEE/CVF International Conference on Computer Vision (ICCV)}, pages 6601--6610, 2023.

\bibitem[Zhang et~al.(2024)Zhang, Jiang, Guo, Yan, Pan, Dong, Qiao, Gao, and Li]{persam2024}
Renrui Zhang, Zhengkai Jiang, Ziyu Guo, Shilin Yan, Junting Pan, Hao Dong, Yu Qiao, Peng Gao, and Hongsheng Li.
\newblock Personalize segment anything model with one shot.
\newblock In \emph{International Conference on Learning Representations (ICLR)}, 2024.

\bibitem[Zhao et~al.(2020)Zhao, Jin, Gao, Dou, and Heng]{zhao2020learning}
Zixu Zhao, Yueming Jin, Xiaojie Gao, Qi Dou, and Pheng-Ann Heng.
\newblock Learning motion flows for semi-supervised instrument segmentation from robotic surgical video.
\newblock In \emph{Medical Image Computing and Computer Assisted Intervention (MICCAI)}, pages 679--689, 2020.

\bibitem[Zhao et~al.(2022)Zhao, Jin, and Heng]{trasetr}
Zixu Zhao, Yueming Jin, and Pheng-Ann Heng.
\newblock {TraSeTR: Track-to-Segment Transformer with Contrastive Query for Instance-level Instrument Segmentation in Robotic Surgery}.
\newblock In \emph{IEEE International Conference on Robotics and Automation (ICRA)}, 2022.

\bibitem[Zhou et~al.(2023)Zhou, Alabi, Wei, Vercauteren, and Shi]{zhou2023text}
Zijian Zhou, Oluwatosin Alabi, Meng Wei, Tom Vercauteren, and Miaojing Shi.
\newblock Text promptable surgical instrument segmentation with vision-language models.
\newblock In \emph{Advances in Neural Information Processing Systems (NeurIPS)}, 2023.

\end{thebibliography}
\end{document}